\documentclass[11pt]{article}
\usepackage[preprint]{acl}
\usepackage{times,latexsym}
\usepackage[T1]{fontenc}
\usepackage[utf8]{inputenc}
\usepackage{microtype,inconsolata,graphicx,booktabs,amsmath,amssymb}
\usepackage{tikz}
\usetikzlibrary{arrows.meta,positioning}
\usepackage{CJKutf8}
\definecolor{ink}{HTML}{172E47}
\definecolor{teal}{HTML}{006F69}
\definecolor{rust}{HTML}{A54823}
\definecolor{pale}{HTML}{E6F4F0}
\definecolor{ice}{HTML}{ECF1F6}
\newcommand{\mainval}[1]{\textcolor{teal}{\textbf{#1}}}
\newcommand{\ZH}{\textsc{Zh}}
\newcommand{\EN}{\textsc{En}}

\hypersetup{pdftitle={Who Promised What? Role Binding in Three-Bit Messages},pdfauthor={Zhiyang Niu, Shirong Cai, Weinan Zhang, Shuhan Qi, Jiajia Zhang}}
\title{Who Promised What?\\Role Binding in Three-Bit Messages}
\author{%
\large Zhiyang Niu$^{1}$\quad Shirong Cai$^{1}$\quad Weinan Zhang$^{2}$\quad
Shuhan Qi$^{1}$\quad Jiajia Zhang$^{1,*}$\\[4pt]
\normalfont\normalsize $^{1}$Harbin Institute of Technology, Shenzhen, China\\
\normalfont\normalsize $^{2}$Harbin Institute of Technology, Harbin, China\\[2pt]
\normalfont\small $^{*}$Corresponding author\enspace\texttt{zhangjiajia@hit.edu.cn}}
\begin{document}
\maketitle

\begin{abstract}
Binding roles and attributes to entities is central to language understanding. A natural way to test whether a representation preserves these relations is to ask who did what. But does success on such questions imply that the representation also tracks changes in the underlying role structure? We study this question in a controlled communication task where a sender compresses three replies into a three-bit message. Readers reliably answer questions about roles with a single holder, yet the message reveals nothing about whether another role has disappeared. The sender can detect when two participants share a role, but it spontaneously learns a one-to-one assignment that conceals this change under uniform random ordering. We derive tight bounds on the trade-off between preserving existing answers and signaling such changes, and show how the text helps the sender decide which answers to protect. Readers can thus recover individual role bindings from a message that gives no indication that the role structure has changed.
\end{abstract}

\section{Introduction}

To follow a conversation or summarize an event, we bind actions and attributes to the right people. As events unfold, a role once held by one person may pass to another, come to be shared, or disappear.

We can test these bindings by asking questions about a summary's source \citep{qags} or swapping two participants and checking that the answers follow them \citep{feng,checklist}. A swap preserves the number of people in each role.

\begin{figure}[t]
\centering
\begin{tikzpicture}[x=1cm,y=1cm,font=\sffamily\small,inner sep=0pt,text=ink]
\fill[ice] (0,0) rectangle (7.60,2.20);
\fill[pale] (0,1.11) rectangle (7.6,1.63);
\foreach \x/\l in {2.17/Sound,3.73/Lighting,5.31/Catering,6.94/Code}
 \node[font=\sffamily\bfseries\footnotesize] at (\x,1.94) {\l};
\foreach \y/\l/\a/\b/\c/\m in {1.37/Original/Firm/Open/Declined/000,.83/Swap/Open/Firm/Declined/011,.29/Repeat/Firm/Open/Open/000}{
 \node[anchor=west,font=\sffamily\bfseries\footnotesize] at (.12,\y) {\l};
 \node at (2.17,\y) {\a};
 \node at (3.73,\y) {\b};
 \node at (5.31,\y) {\c};
 \node[font=\ttfamily\bfseries] at (6.94,\y) {\m};}
\draw[ink!40] (6.22,.12)--(6.22,2.08);
\draw[teal,thick,-{Stealth[length=3pt]}] (2.68,1.33)--(3.19,.86);
\draw[teal,thick,-{Stealth[length=3pt]}] (2.68,.86)--(3.19,1.33);
\draw[rust,thick] (4.74,.065)--(5.88,.065);
\end{tikzpicture}
\caption{The learned code tracks a swap of two replies. When the caterer changes a refusal to a conditional offer, the message stays \texttt{000}. The reader still identifies Sound as confirmed and wrongly reports that Catering declined.}
\label{fig:opening}
\end{figure}

In Figure~\ref{fig:opening}, exchanging two suppliers' replies changes who confirmed a booking. Suppose instead that the caterer replaces a refusal with a second conditional offer. The message still identifies who confirmed but now falsely implies that someone declined.

An evaluator who asks only questions with unique answers has already checked their premises \citep{squad}. An organizer deciding whether to seek a replacement must infer from the message whether anyone declined. Can the message preserve individual bindings while concealing this change?

We separate recognition from communication \citep{lowe}. A writer compresses three replies into three bits before the reader receives a question. Inspecting every symbol lets us determine whether any reader could detect repetition.

Trained on simulated bookings with one supplier per role, the writer spontaneously learns a code that assigns each role exactly once. On 180 held-out bookings, its scores detect repetition with 92.2\% balanced accuracy before assignment. Readers reliably identify who holds the one role that remains unique. Yet under uniform ordering, all six assignments are equally likely with or without repetition. No reader can detect the change above chance from one message.

Can the writer warn the reader? Keeping every answer would preserve even the false refusal. Given the old assignment and a binary warning, we derive tight bounds for preserving all answers or one designated answer. With true roles available, we give an optimal code when only valid questions require correct answers.

In exploratory tests on regrouped Circa replies \citep{circa} and SNLI hypotheses \citep{snli}, we hold alarms and revised inputs fixed. Using the texts to choose which answer to protect raises accuracy on the remaining question by 8.28 and 6.85 points over a randomized control matching each role's protection rate in expectation. Evaluations should test both recovery of individual bindings and detection of structural changes.

\section{Testing bindings and role structure}
\label{sec:contract}
A writer compresses three texts $x=(x_1,x_2,x_3)$ into a three-bit message $M=f(x)$. In a booking, the slots are sound, lighting and catering. Each reply expresses a firm offer ($F$), an open condition ($O$) or a refusal ($D$). Given only $M$ and a role $q$, a reader returns a slot $g_q(M)$. We ask for a single slot, so a question is valid here when exactly one text has role $q$.

\paragraph{Two edits.}
A \emph{balanced} triple contains one text per role. Swapping two replies preserves the bag of words and one answer while exchanging the other two. We weight all six placements equally. \emph{Joint} accuracy requires all three answers to be correct. Knowing one answer without distinguishing the two remaining orders gives at most $1/2$.

Replacing the caterer's refusal with another conditional offer in Figure~\ref{fig:opening} leaves only \emph{Who confirmed?} with a unique answer. In each such \emph{repeated} triple one role occurs twice and another disappears. For \emph{Single} accuracy the evaluator selects the remaining role (the singleton) and scores its slot. Only the reader is told which role to locate. We again weight all six placements equally, including both orders of the two replies sharing a role.

\paragraph{Detecting repetition.}
Can a reader tell when a question has lost its premise? A detector predicts whether the triple is balanced ($R=0$) or repeated ($R=1$). It receives one message, without the earlier booking or a question selected by the evaluator. Balanced accuracy (BA) averages sensitivity and specificity. An alarm flags the group for review. In the example it would prompt the organizer to check the replies without specifying which role disappeared. With perfect recognition, six symbols suffice for all valid questions, whereas answering or abstaining correctly for every role on arbitrary triples requires 16 (Appendix~\ref{app:proof}).

\section{A learned code that hides repetition}
\label{sec:method}
We train the writer and readers only on balanced bookings. Will they continue to assign each role exactly once when a supplier changes a reply? We specify the slots and number of clusters. Neither the cluster centers nor the readers' choices are required to form permutations.

\subsection{Learning from handovers}
For each fictional booking we give a language model a common setting and style, then request English replies separately by intended role. We request a handover naming all services for each training placement. The intended roles let us track each reply across slots. A second reference comes from a language model teacher choosing a service for each decision from an English handover. Its choices can differ from the intended roles.

\paragraph{Two logs.}
The writer trains on replies and Chinese handovers for 240 events. The readers train on English handovers and teacher choices for 80 other events. This tests whether binding survives separate training on different events and languages \citep{yamane}. At inference the writer sees only the incoming replies.

For each service we extract its clauses with a bilingual glossary and replace the service name with a generic term. We embed each block with Qwen3-Embedding-0.6B \citep{qwen} and subtract the mean embedding in that handover. For each of 720 writer replies, we average its six centered vectors and project the average onto the leading two singular directions of the matrix of such averages. A shared ridge regression from word and character TF--IDF features predicts these two coordinates, $z_i$, from reply $x_i$. Appendix~\ref{app:setup} gives prompts, sources and training details.

\paragraph{One shared symbol.}
We concatenate $z_i-\bar z$ in service order, cluster the resulting vectors by $k$-means with $k=6$, and send the nearest center's index. To fit readers we project centered English clause vectors onto the same axes and use the nearest writer center. Ridge regression from its one-hot index predicts the teacher's three distributions over services. Taking the winning service for each question gives a table of 18 choices. The fit has no requirement that these three choices be distinct.

\subsection{What the readers recover}
\paragraph{Which answers should count as correct?}
On 120 held-out events (panel A), separating service clauses raises teacher agreement from 57.0\% to 82.5\% for continuous representations. The teacher chooses the firm supplier for cancellation in 356 of 720 placements and the declining supplier in 363, yet matches the intended roles on about 99\% of the other two decisions. Given this ambiguity, we score binding against intended roles and report teacher agreement separately (Appendix~\ref{app:controls}).

\begin{table}[t]
\centering\small\setlength{\tabcolsep}{3.6pt}
\begin{tabular}{@{}lrrrr@{}}
\toprule
&\multicolumn{2}{c}{B, 180 events}&\multicolumn{2}{c}{C, 60 events}\\
\cmidrule(lr){2-3}\cmidrule(l){4-5}
Three-bit writer & Joint & Single & Joint & Single\\
\midrule
Whole report & 8.1 & 41.0 & 5.3 & 38.1\\
Shuffled clauses & 12.3 & 35.7 & 8.3 & 19.2\\
Service clauses & \mainval{99.4} & \mainval{97.8} & \mainval{96.7} & \mainval{86.7}\\
English character & 100.0 & 97.2 & 93.3 & 83.3\\
Reader log only & 97.2 & 91.1 & 83.3 & 73.3\\
Paired training & 99.4 & 92.8 & 93.3 & 76.7\\
\bottomrule
\end{tabular}
\caption{Role recovery on bookings (\%). Joint evaluates balanced inputs and Single evaluates repeated ones. The first three writers learn from Chinese reports. The others use English reports or direct choice supervision.}
\label{tab:booking}
\end{table}

\paragraph{Matched bookings.}
We fix the three-bit code after A. Panel B supplies 180 new events with one matched replacement each. Half use indirect replies. For each style there are 15 events per ordered pair of singleton and repeated roles. We use \texttt{deepseek-flash} for A and B. In C a different assistant writes all four replies together for each of 60 more events in two batches. The main code was fixed before B's teacher choices and before scoring C. We added joint recovery on B retrospectively.

\paragraph{Binding survives a change in composition.}
In B the readers recover all three roles in every placement of 179 of 180 balanced events (99.4\%, 95\% interval [98.3, 100]). The one error confuses an open condition with a refusal. Even when both confirmation and refusal contain \emph{committed}, as in \emph{fully committed elsewhere}, the readers distinguish them in all 19 such events. Shuffling the correspondence between reports and placements largely eliminates this success. Character features also work well with two English logs (Table~\ref{tab:booking}).

Replacement changes the symbol in 79 of 180 events. In 75 of these, the answer for the singleton stays the same. Across all events this answer is correct on \emph{both} sides of the edit in 176 cases (97.8\%, [95.6, 99.4]). In C the count falls to 51 of 60. Single in Table~\ref{tab:booking} scores only the repeated side.

We can see a symbol change by comparing two messages. What can an organizer infer from the new message alone?

\subsection{Opening the codebook}
\label{sec:capacity}
\begin{figure}[t]
\centering
\begin{tikzpicture}[x=1cm,y=1cm,inner sep=1pt,font=\sffamily\small,text=ink]
\node[anchor=west,font=\sffamily\bfseries\footnotesize] at (0,3.40) {LEARNED VECTORS};
\draw[ink!30,->] (0,1.55)--(3.25,1.55);
\draw[ink!30,->] (1.28,.12)--(1.28,2.86);
\draw[ink!40] (.42,.51)--(.50,2.62)--(2.93,1.52)--cycle;
\fill[teal] (.42,.51) circle (3pt);
\fill[rust] (.50,2.62) circle (3pt);
\fill[ink] (2.93,1.52) circle (3pt);
\node[text=teal] at (.44,.22) {Firm};
\node[text=rust] at (.48,2.9) {Open};
\node[text=ink] at (2.72,1.12) {Declined};
\node[anchor=west,font=\sffamily\bfseries\footnotesize] at (3.66,3.40) {SIX CENTERS};
\foreach \x/\l in {5.04/S,6.10/L,7.16/C}{\node[font=\sffamily\footnotesize] at (\x,2.85) {\l};}
\foreach \y/\id/\a/\b/\c in {2.46/000/F/O/D,2.02/001/D/O/F,1.58/010/O/D/F,1.14/011/O/F/D,.70/100/F/D/O,.26/101/D/F/O}{
\node at (4.06,\y) {\texttt{\id}};
\foreach \x/\v in {5.04/\a,6.10/\b,7.16/\c}{
\def\col{ink}\ifnum\pdfstrcmp{\v}{F}=0\def\col{teal}\fi\ifnum\pdfstrcmp{\v}{O}=0\def\col{rust}\fi
\fill[\col!11] (\x-.43,\y-.187) rectangle (\x+.43,\y+.187);
\node[text=\col,font=\sffamily\bfseries\small] at (\x,\y) {\v};}}
\end{tikzpicture}
\caption{The six learned centers (right) are permutations of three vectors (left). The columns correspond to sound, lighting and catering. We infer the role of each vector from the choices of separately trained readers.}
\label{fig:code}
\end{figure}

Reshape each center into three two-dimensional blocks. The 18 blocks contain just three vectors up to $10^{-12}$ in Euclidean distance. All six permutations occur. Each reader consistently selects the service containing the same vector, allowing us to name them $c_F,c_O,c_D$ (Figure~\ref{fig:code}).

In an exact permutation code, permuting the prototypes leaves both the sum of their squared norms and the term involving $\bar z$ in the squared distance unchanged. The writer therefore solves
\begin{equation}
 T=\arg\max_{\pi\in S_3}\sum_i z_i^\top c_{\pi(i)}.
 \label{eq:assign}
\end{equation}
Here $T$ maps slots to roles and $T^{-1}(q)$ gives the old answer to $q$. In Figure~\ref{fig:opening}, even when no supplier declines, $T$ must assign someone the refusal.

\paragraph{Before assignment.}
We can also take the highest-scoring role $j$ for each reply independently, using $z_i^\top c_j$ before centering. Centering leaves the best permutation unchanged but can alter these individual choices. We warn when exactly two choices coincide. The third supplies an estimated singleton role and slot. This rule detects repetition with 92.2\% BA in B.

\paragraph{After assignment.}
The shared predictor moves each score with its reply. With a unique maximum, the assignment follows, so every fixed triple yields each assignment once across its six placements. We observed no ties and verified Equation~\ref{eq:assign} on every placement in B and C. Under uniform ordering,
\[
  \Pr(M=m\mid R=r)=1/6,\quad r=0,1
\]
for every used symbol, even within each designated question. A replacement can change which placement yields a symbol while leaving its frequency unchanged. Even a reader who knows the full codebook scores only 50\% BA from one message.

\section{The cost of transmitting a warning}
\label{sec:warning}
Can the writer use the two spare symbols to signal a repeated role? Each of the six assignments needs a distinct symbol to preserve every old answer. At most two assignments can then have a second symbol for warnings. How much more can the reader learn if some answers may change?

The writer computes the old assignment $T$ and a binary \emph{warning} $G$ from the texts. The reader's prediction of repetition is an \emph{alarm}. The warning may be wrong but must be invariant to placement. Assume $T$ follows permutations of the texts, with any ties broken equivariantly in distribution. Under uniform placement, $T$ is uniform even conditional on $(R,G)$. In Theorems 1 and 2 the encoder sees only $(T,G)$.

Let $A(X)$ denote the best BA from $X$ alone. If both values of $G$ occur, let $Q_g=\Pr(M\mid G=g)$. Write $h=\mathrm{TV}(Q_1,Q_0)$ for the total variation distance. Then
\begin{equation}
 A(M)-\tfrac12=h\big(A(G)-\tfrac12\big).
 \label{eq:factor}
\end{equation}
For $A(G)>1/2$, $h$ is the fraction of the warning's advantage that reaches the reader. To see why, let $u_r=\Pr(G=1\mid R=r)$. The difference in message laws between repeated and balanced inputs is $(u_1-u_0)(Q_1-Q_0)$. The best BA is one half plus half the total variation distance between the two laws. This separates recognition in the text from loss in the code.

\subsection{Preserving every answer}
\textbf{Theorem 1.} \emph{Let the message have $6+s$ possible values, $0\le s\le6$. If the decoder must recover $T$ on every input, then $h\le s/6$, with equality attainable.}

\paragraph{Proof.}
Different assignments must use disjoint sets of symbols. At most $s$ of the six assignments can have more than one spelling. For every other assignment, the two conditional message laws agree. This bounds their total variation by $s/6$. Give each of $s$ assignments a second spelling, or \emph{alias}, and use it exactly when $G=1$. On these assignments a reader sees $G$ exactly. On the others it learns nothing about $G$. Whether the reader sees $G$ is independent of $(R,G)$, attaining the bound. \hfill$\square$

With three bits, $s=2$. The reader can recover the warning for one third of assignments. Even a perfect warning therefore yields at most $2/3$ BA. This requirement preserves even answers to invalid questions. The reader must recognize the two aliases. All 15 ways to assign them to distinct old symbols give the same BA.

\subsection{Preserving one named answer}
Suppose the organizer wants to keep the old answer to \emph{Who confirmed?} Keep the original six table entries, assign the two extra symbols to permutations and leave the message untouched when $G=0$. On warnings, limit the fraction of revised assignments to $\Pr(\widehat T\ne T\mid G=1)\le d$, where $\widehat T$ is the decoded assignment.

\begin{figure}[t]
\centering
\begin{tikzpicture}[x=.965cm,y=1cm,inner sep=1pt,font=\sffamily\small,text=ink]
\foreach \x/\lbl in {.84/Firm slot,2.75/Old pair,5.20/On warning,7.14/Alarm}{
\node[font=\sffamily\bfseries\footnotesize] at (\x,2.54) {\lbl};}
\foreach \y/\pos/\even/\odd/\out/\flag in {2.01/1/FOD/FDO/FOD*/Copy,1.29/2/DFO/OFD/DFO*/Copy,.57/3/ODF/DOF/ODF/Original}{
\fill[ice] (0,\y-.30) rectangle (7.89,\y+.30);
\node at (.84,\y) {\pos};
\node[font=\ttfamily\small] at (2.24,\y) {\even};
\node[font=\ttfamily\small] at (3.22,\y) {\odd};
\draw[ink!60,-{Stealth[length=4pt]}] (3.78,\y)--(4.52,\y);
\node[font=\ttfamily\bfseries\small,text=teal] at (5.20,\y) {\out};
\node[font=\sffamily\footnotesize] at (7.14,\y) {\flag};}
\draw[ink!35] (1.61,.31)--(1.61,2.28);
\end{tikzpicture}
\caption{Preserving the firm answer. Each row pairs two assignments that agree on the firm slot. On a warning both use the displayed rotation. A star marks an alias. The last rotation also occurs without a warning, once in six orders, limiting the detector.}
\label{fig:pair}
\end{figure}

\noindent\textbf{Theorem 2.} \emph{Under these requirements the best attainable fraction satisfies}
\begin{equation}
 h_{\max}(d)=\min\{1/3+d,\ 5/6\},
 \label{eq:front}
\end{equation}
\emph{for $0\le d\le1$. Deterministic encoders attain the bound at multiples of $1/6$. Randomized encoders fill the segments.}

\paragraph{Proof.}
For any warning encoder, revert the changed triples to their old symbol. The result preserves every answer. Restoring the changes can increase total variation by at most $d$. This gives the first bound.

Group the six assignments by the protected answer (Figure~\ref{fig:pair}). Each of three pairs has mass $1/3$ under either value of $G$. At least one pair has no extra symbol. Its two symbols each have mass $1/6$ without a warning. With a warning their masses sum to $1/3$, leaving at least $1/6$ overlap. Thus $h\le5/6$.

Call an assignment even if an even number of swaps takes it to $FOD$. The three even permutations are precisely the cyclic rotations of $FOD$. Give two pairs an alias each for the even member. First use the aliases only for the assignments they copy. Now in each of the three pairs in turn, send the even member's warning symbol for the odd member as well. Each step changes one more assignment in six and removes $1/6$ of overlap. Randomizing the last step gives intermediate values. \hfill$\square$

At $d=1/2$, a detector marks two aliases and one old rotation. Every warning raises an alarm, as does one sixth of inputs without a warning. If changes are also allowed when $G=0$, one can transmit $G$ perfectly by changing one more row in the pair without an alias. Appendix~\ref{app:frontier} gives the minimum overall cost and an exhaustive check.

\subsection{Preserving the answer that remains valid}
\label{sec:sharp}
Suppose a second supplier confirms and the third declines. Protecting the old answer to \emph{Who confirmed?} gives no guarantee about the only valid question, \emph{Who declined?} What detection is possible if every valid question must be answered correctly? Give the encoder the true roles and let it choose a new code. A balanced input must identify one of six permutations. A repeated input need only locate the singleton for its role. Exactly one rotation in Figure~\ref{fig:pair} does so.

More generally, suppose $n\ge3$ roles occur once each or exactly one pair repeats with one role absent. Write $N=n!$. With $N\le K\le3N/2$ symbols, uniform placement and exact answers to all valid questions, the best BA is
\begin{equation}
 \mathrm{BA}^{*}(K)=\tfrac14+\frac{K}{2N}.
 \label{eq:optimal}
\end{equation}
Indeed, fix the duplicated and missing roles. The $N/2$ repeated assignments all differ on valid answers. If $b$ symbols signal balance, specificity is at most $b/N$ and sensitivity at most $2(K-b)/N$, each capped at one. Their average peaks at $b=K-N/2$.

To attain this, complete the singleton answers to the unique even permutation by filling the two remaining slots. The other completion reverses parity. Use a symbol for each permutation and give $K-N$ even permutations aliases used only on repetitions. Mark the aliases and the even permutations without aliases. This detects every repetition with $3N/2-K$ false alarms per $N$ balanced assignments. For three roles, perfect detection needs nine symbols. With eight, BA can reach $91.7\%$.

\subsection{Comparing changes on the same inputs}
\label{sec:matched}
With a perfect warning, Theorem 2 also gives 91.7\% BA at $d=1/2$. The two constructions reach the same detection rate while protecting different answers. On text, the writer must estimate both the singleton role and its slot. A direct adaptation of the second construction chooses the rotation matching that estimate on every warning. This can revise an assignment that was already even.

To isolate the choice of answer within a revision, we compare two rules. Both leave the original message untouched when $G=0$. On a warning, both keep any even assignment, using its alias when available. For an odd assignment on a warning, \textbf{Fixed} uses the construction of Theorem 2 at $d=1/2$, choosing the rotation that preserves the old answer to one named question. \textbf{Adaptive} chooses the rotation matching the estimated singleton. Each rotation agrees with an odd permutation on exactly one answer. Both rules therefore revise the same inputs and change two answers apiece.

Adaptive uses text evidence beyond $(T,G)$ and may change any named answer. It raises exactly the same alarms as Fixed, transmitting $5/6$ of the writer's advantage. Appendix~\ref{app:proof} shows why the particular rotation adds no evidence of repetition. Does choosing it from the texts help preserve the one valid answer?

\section{From recognition to transmission}
\label{sec:human}
How useful is the warning that reaches the reader? For bookings, we use the warning from the independent role scores in Equation~\ref{eq:assign}. On human-written Circa and SNLI texts we impose the permutation structure that emerged in the bookings. In each case we measure how well the writer recognizes repetition, then send its warning using either aliases alone or the rotation rules.

\subsection{Warnings from text}
\paragraph{Circa.}
For a question about whether spicy food is acceptable, three crowd-written answers are \emph{Oh I love hot peppers}, \emph{If it's not too spicy}, and \emph{I react to the smallest amount of spice badly} \citep{circa}. Replacing the first with another conditional reply leaves the last as the only refusal.

We group answers to the same question by affirmative, conditional affirmative and negative votes. For 514 writer questions we obtain Chinese paraphrases. English paraphrases and labels on 172 other questions give the reader log. We fit three prototypes to the centered report vectors, requiring one of each per group. The writer predicts their coordinates from the question and each reply. We choose one global mapping to stance names on the reader log. This uses the known composition of the training groups. Appendix~\ref{app:human} gives the fit and controls.

We use 362 development questions and a separate panel of 102 scored earlier on balanced triples under a broader voting rule. For these 102, another 552 replies supply 1,104 edits, since each can replace either answer of a different stance. We average edits within question. Normalized test questions and answer strings are disjoint from the training logs.

\paragraph{SNLI.}
We group human-written hypotheses by premise and label them entailment, neutral or contradiction \citep{snli}. For each of 1,000 held-out premises, we take one hypothesis per relation and a fourth that repeats one relation. We test both replacements, yielding 2,000 matched edits from 4,000 distinct hypotheses. A separate logistic regression uses hypothesis words and premise overlap, trained on 25,000 pairs with no normalized text shared with these groups. All rows come from the training partition. The evaluation concerns a new grouping task. Each premise contributes equally.

\paragraph{Using uncertainty.}
A hard prediction can discard a reading that makes a duplicate plausible. For Circa and SNLI we therefore compare two sets of readings, the six permutations $H_0$ and the 18 assignments $H_1$ containing one repeated pair. Given role probabilities $p_{ij}$ for each text, define
\begin{equation}
 L(H)=\frac{1}{|H|}\sum_{s\in H}\prod_i p_{i,s_i}.
 \label{eq:soft}
\end{equation}
We warn if $L(H_1)>L(H_0)$. The highest-product reading in $H_1$ supplies the estimated singleton. This model weights assignments equally within each set. The old assignment maximizes the product in $H_0$. We use the classifier probabilities on SNLI. On Circa, we fit a positive scale and two offsets on 2,172 development replies. These preserve every old permutation because each offset enters once.

\paragraph{Uncertainty and scope.}
We use 8,000 paired bootstrap draws of whole events, questions or premises, retaining all placements, both arms and all edits. Booking draws are stratified by design. Intervals are pointwise 95\% percentile intervals conditional on the fitted models. The recodings are exploratory. We developed the soft warning after inspecting hard predictions on Circa. We designed the matched comparison after examining the two original rotation policies.

\subsection{Detection after encoding}
\begin{table}[t]
\centering\small\setlength{\tabcolsep}{3.4pt}
\begin{tabular}{@{}lrrrrr@{}}
\toprule
Panel & Writer & Aliases & Rotate & TPR & FPR\\
\midrule
Booking B &92.2&64.1&85.2&96.3&25.9\\
Booking C &73.3&57.8&69.4&88.9&50.0\\
Circa &60.7&53.6&58.9&72.9&55.1\\
SNLI &61.6&53.9&59.6&68.7&49.4\\
\bottomrule
\end{tabular}
\caption{Detecting a repeated role (\%). The first three scores are BA for the writer's warning, an encoding preserving all answers, and either matched rotation rule. The last columns give the rotation rules' true and false positive rates. The original message scores 50 throughout.}
\label{tab:recode}
\end{table}

In B the writer warns on 95.6\% of repeated and 11.1\% of balanced inputs. Its BA of 92.2\% puts it 42.2 points above chance. Aliases transmit one third of this advantage, either rotation rule five sixths (Table~\ref{tab:recode}). The reader thus reaches 64.1\% BA when preserving every answer and 85.2\% [82.6, 87.5] with revisions. These fractions follow from the constructions. The quality of the warning depends on the texts. In C the writer already flags 40\% of balanced inputs. With rotations, the false alarm rate reaches 50\%.

On the human-written texts, even the writer has difficulty recognizing repetition. Choosing the most likely role for each text discards alternatives that could form a repeated pair. On Circa, rotations using these hard choices score 53.1\% BA before calibration. Holding calibrated probabilities fixed, averaging over assignments raises BA from 52.5\% to 58.9\%, a paired gain of 6.4 points [2.0, 11.1]. Every original assignment stays the same.

On SNLI, averaging likewise improves the writer's BA from 55.6\% to 61.6\% [59.9, 63.4]. Preserving every answer leaves the reader near chance at 53.9\% [53.3, 54.5]. Rotations falsely flag about half the balanced groups in both corpora.

\section{Which old answer should survive?}
\label{sec:results}
\begin{table*}[t]
\centering\small\setlength{\tabcolsep}{5.5pt}
\begin{tabular}{@{}lrrrrrrrrr@{}}
\toprule
&\multicolumn{2}{c}{Original or aliases}& & \multicolumn{2}{c}{Fixed}&\multicolumn{2}{c}{Adaptive}&\multicolumn{2}{c}{Matched to Adaptive}\\
\cmidrule(lr){2-3}\cmidrule(lr){4-4}\cmidrule(lr){5-6}\cmidrule(lr){7-8}\cmidrule(l){9-10}
Panel &Joint&Single&Change&Joint&Single&Joint&Single&Mix&Gain [95\% interval]\\
\midrule
Booking B &99.4&97.8&26.7&94.4&67.5&94.2&\mainval{96.1}&67.1&29.06 [27.27, 30.72]\\
Booking C &96.7&86.7&31.7&78.3&63.3&79.2&\mainval{78.3}&61.2&17.16 [12.45, 21.91]\\
Circa &68.6&72.0&28.4&56.4&56.6&61.8&\mainval{68.8}&60.5&8.28 [6.18, 10.29]\\
SNLI &68.1&69.1&25.4&60.6&59.1&61.4&\mainval{65.8}&58.9&6.85 [5.92, 7.78]\\
\bottomrule
\end{tabular}
\caption{Accuracy (\%) when policies revise the same triples and raise the same alarms. Change averages both conditions and is identical for Fixed, Adaptive and the mixture. Fixed protects the firm, affirmative or entailment answer. Mix scores the singleton when the protected role is sampled independently of the example with Adaptive's frequencies on changed repeated triples. Gain is Adaptive minus Mix in percentage points, computed before rounding.}
\label{tab:matched}
\end{table*}

The organizer may still need to act on a confirmation after an alarm. Fixed and Adaptive raise the same alarms and revise the same inputs (Section~\ref{sec:matched}). Which rule keeps the answer that matters?

\subsection{Two choices for the same warning}
Consider three hypotheses for the SNLI premise \emph{A black dog jumps in the snow.}
\begin{quote}\small
1.\quad An animal jumping\\
2.\quad Nothing is jumping\\
3.\quad There is a black dog in the snow.
\end{quote}
The third replaces a neutral hypothesis about playing with a ball. The first and third now both follow from the premise. Only the second contradicts it. The old code assigns entailment, contradiction and neutrality in that order. A warning fires. Fixed preserves entailment in slot 1 and moves contradiction to slot 3. Adaptive keeps contradiction in slot 2. Both readers see an alarm, but only Adaptive preserves the valid answer.

\paragraph{Preserving a correct answer.}
Both rules raise alarms on 68.7\% of repeated and 49.4\% of balanced SNLI inputs. The main difference is how often they displace a correct singleton answer. Fixed does so on 14.0\% of repeated placements and Adaptive on only 8.0\%. They differ less in how often they repair an error (3.9\% and 4.7\%). Together these effects give Adaptive a gain of 6.7 points [5.5, 8.0] in Single (Table~\ref{tab:matched}).

On Circa the gain is 12.2 points [9.9, 14.4]. On B and C it is 28.6 and 15.0 points. The gain comes at a cost for readers who always need the same answer. For example, on SNLI Adaptive changes 17.8\% of old entailment answers. Fixed changes none. Both lose joint accuracy relative to using only aliases.

\paragraph{Choice of protected role.}
A fixed preference may itself help if some roles are more useful to protect. On SNLI protecting neutrality or contradiction changes little (58.3\% or 59.4\% Single). On Circa protecting the conditional reply instead of the affirmative one improves Single from 56.6\% to 63.6\%, narrowing the gap to Adaptive.

Could Adaptive gain simply by favoring certain roles? On the repeated SNLI triples it revises, Adaptive preserves entailment 28.3\% of the time, neutrality 35.7\% and contradiction 36.0\%. On the same revisions, \textbf{Mix} draws a role with these probabilities independently of the texts. We compute expected Single accuracy, re-estimating frequencies in each bootstrap draw. With frequencies matched in expectation, Adaptive still gains 6.85 points on SNLI and 8.28 on Circa. The text thus helps readers retain more correct answers at the same detection rate. In both corpora, Single remains about three points below the original code.

\paragraph{Knowing the role or locating it?}
A further control predicts which role remains unique and then protects the old answer to that question. Adaptive instead uses both the predicted role and its predicted slot. Suppose the estimated singleton is a refusal in slot three, but the old assignment puts it in slot two. The control keeps slot two. On a changed triple Adaptive chooses the rotation placing the refusal in slot three. This distinction adds 2.2 points [1.7, 2.8] on SNLI and 3.1 [2.1, 4.1] on Circa. The estimate of who holds the role contributes beyond predicting its name.

\paragraph{Allowing further revisions.}
Always following the estimated singleton on a warning can also revise even permutations. On SNLI this changes 29.49\% of answer triples versus 25.44\% for Fixed, with identical detection. Single rises from Fixed's 59.05\% to 65.50\%, a gain of 6.45 points [5.08, 7.88]. Fewer revisions alone need not preserve more correct answers.

\subsection{Sensitivity to labels and lexical cues}
\paragraph{Uncertain votes.}
Circa pools probable and definite answers in the extra panel. Every balanced triple in this panel needs pooling to obtain its three labels. Among the edited triples, however, 378 from 85 questions receive the same labels for all three replies under both voting rules. On these inputs Adaptive retains 73.2\% Single versus 55.3\% for Fixed. Its advantage over the mixture is 5.4 points [2.7, 8.0]. This checks the labels on the surviving question while retaining the original selection procedure.

\paragraph{Hypothesis-only cues.}
The SNLI elicitation protocol can leave lexical clues to the relation even without the premise \citep{artifacts}. We refit on hypothesis unigrams and bigrams alone. Writer BA falls from 61.6\% to 56.9\% and Adaptive's Single from 65.8\% to 59.9\%. Its gain over the mixture remains 5.1 points [4.3, 6.0]. Lexical cues in the hypotheses can therefore account for part of the gain even without access to the premise.

\paragraph{Abstaining on an alarm.}
These gains matter when a reader still uses an answer after an alarm, for instance to cancel a backup for a confirmed booking. If the reader suspends every decision on an alarm, the two policies behave identically and even valid answers go unused. Appendix~\ref{app:human} tests whether a separate Circa reader can abstain on individual questions.

\section{Related work}
\paragraph{Binding and answerability.}
Relational binding links entities to attributes \citep{feng,dai}. Swapping two replies tests whether these links follow the texts. Questions about a summary's source probe consistency \citep{qags}, and unanswerable questions test whether readers abstain when evidence is missing \citep{squad}. Grouping Circa answers by question \citep{circa} or SNLI hypotheses by premise \citep{snli} lets us remove a role while preserving another binding. We ask whether a message written before the question arrives reveals that a premise has failed.

\paragraph{Learning a shared language.}
A sender can serve several listeners with distinct interests \citep{lee}. Measuring what the sender communicates separately from how listeners respond is central to evaluating emergent communication \citep{lowe}. \citet{chaabouni} separate generalization to new combinations from how easily new readers learn a code. Here we enumerate all symbols to measure what even an ideal reader could recover. The booking model connects separate logs by mediated learning \citep{yamane,yamane23}, multilingual representations \citep{reimers} and discrete prototypes \citep{tucker}. Circa uses group constraints \citep{wagstaff}.

\paragraph{Functional compression.}
One representation can serve several downstream functions \citep{feizi}. In zero-error computation, two inputs need different symbols if a shared valid query requires different outputs \citep{charp}. Preserving an existing answer table also protects mistakes and answers to invalid questions. These two requirements yield different detection limits.

\section{Conclusion}
The organizer can learn who confirmed and still have no way to tell that nobody declined. In our bookings, the writer's scores help detect repetition before assignment. The learned code assigns each role once and follows the replies as they move. Under uniform ordering each symbol is thus equally likely with or without repetition. Preserving all old answers leaves two spare symbols, enough to transmit one third of an invariant binary warning's advantage over chance.

Allowing revisions improves detection. On regrouped Circa and SNLI texts, using the content of each triple to choose which answer to keep preserves more valid answers than matching the same protection rates at random. Both policies revise the same inputs and raise identical alarms. Evaluating a handover thus calls for two tests. Can the reader tell that a role has disappeared? Can it still locate the person whose role remains unique?

\section*{Limitations}
The three-bit field is a controlled setting for comparing decisions. Our results concern one message per group, no side information about its content and a fixed set of role questions. The bounds require uniform ordering and an equivariant old assignment. The compatibility results restrict the encoder to an assignment and a binary warning. A writer with richer evidence can use a different warning or select a rotation as in Adaptive. A warning of repetition alone cannot tell the reader which questions to withhold.

The booking study uses fictional suppliers in known threads. Generation instructions give intended roles. We lack independent human judgments of the resulting texts and the ambiguous cancellation question. Generator and format change together in C, which has only two writing sessions. The human-written corpora supply separate tests of role binding. Their questions, premises and replacements are selected by label availability. The grouped task does not estimate how frequently real groups disagree or what errors a deployed system would make. Lexical cues may depend on the source. The matched policies and the calibration analyses warrant independent evaluation.

\section*{Ethical considerations}
The bookings are simulated. Acting on real cancellations would require checking the replies. Only public Circa training exchanges were sent for paraphrasing. We use public labeled data for research and include attribution and source row identifiers with the offline materials.

\section*{Acknowledgments}
We used AI assistance for brainstorming, writing, and code development.

\bibliography{references}
\clearpage
\appendix
\section{The cost of changing both branches}
\label{app:frontier}
Retain one named answer, the six old table entries and two aliases. Continue to assume uniform placement and an encoder with inputs $(T,G)$. Now permit changes under either value of the warning. Write $d_g=\Pr(\widehat T\ne T\mid G=g)$ and let $p$ be the probability of the less frequent warning value under the input mixture used to measure changes. For any desired $h\in[0,1]$, the minimum overall change rate for attaining at least $h$ is
\begin{equation}
 p(h-1/3)_+ + (1-2p)(h-5/6)_+ ,
\end{equation}
where $(z)_+=\max(z,0)$. This permits randomized encoders.

\paragraph{Lower bound.}
Restoring changed triples on both branches gives $h\le1/3+d_0+d_1$. A pair without aliases has two symbols. Restore the changed triples within this pair on branch $g$ only. The unchanged triples there already use their original symbols. This gives masses $1/6$ each on this branch. Their total on the other branch is $1/3$, forcing at least $1/6$ overlap. Restoring the pair costs at most $d_g$ in total variation. This gives $h\le5/6+d_g$ separately for $g=0,1$. Thus the more frequent branch must pay at least $(h-5/6)_+$ changes and the sum of rates is at least $(h-1/3)_+$. Weighting gives the claim.

\paragraph{Construction.}
Designate the rare branch as the warning and use Theorem~2 until $h=5/6$. Then the pair without an alias uses only its even member for the rare branch. For the frequent branch change the even member to the odd one. This removes all remaining overlap and changes $1/6$ of this branch. Randomizing the last operation gives the entire interval. In particular for $p=1/2$ the cheapest way to transmit the warning perfectly changes one third of old triples.

\paragraph{Enumeration.}
We group the six old assignments into pairs by the protected answer. Each of two spare symbols can decode to any assignment, giving 36 ordered tables. For each value of $G$ and each old assignment we enumerate all symbols with the protected answer, then check every pair of branch maps. This gives 3,305,856 deterministic encoders. In units of sixths, the attained $(d_{\rm rare},d_{\rm frequent},h)$ at the successive steps are $(0,0,2)$, $(1,0,3)$, $(2,0,4)$, $(3,0,5)$ and $(3,1,6)$. The verification checks the upper bounds on every table. Under full preservation, the construction in Theorem~1 reveals $G$ independently with probability $s/6$ and otherwise erases it. Hence it also retains this fraction of the mutual information between $G$ and $R$. We verify this identity for all 15 distinct alias pairs on the booking and Circa panels.

\section{Premise split and policy checks}
\label{app:premise}
\paragraph{Sampling.}
From the SNLI training file, discard invalid labels and group rows by exact premise. Shuffle the sorted eligible premises and then their rows with seed 771639. Greedily take one hypothesis per label and the first additional hypothesis. Enforce distinct normalized hypotheses and previously unused premise and hypothesis strings across groups. Normalize by lowercasing and extracting word sequences. Hold the 1,000 selected groups out, shuffle all labeled rows and take the first 25,000 with no normalized text in the evaluation set. They represent 22,674 normalized premises.

\paragraph{Scores.}
For each hypothesis we append tagged copies of its words missing from the premise. We take sublinear TF--IDF unigrams and bigrams with document frequency at least two and at most 20,000 features. Additional features are fractions of unique words shared, relative to each text, and the count of distinct new words and hypothesis length, both divided by ten. We fit class-balanced multinomial logistic regression with $C=1$, L-BFGS and tolerance $10^{-7}$. Individual accuracy is 66.3\%. No best permutation or one-pair reading ties. The data and scripts preserve source row indices and test all six orders. Our dog example is edit 296, placement 1 (zero-based). The two recodings use aliases for the rotations mapping slots to $(E,N,C)$ and $(N,C,E)$, where $E,N,C$ denote entailment, neutral and contradiction.

For the hypothesis-only check we drop the premise-derived features, including the tagged copies of new words. All other fit settings are unchanged. Ties within $10^{-10}$ are broken by ordering hypotheses by normalized text and taking the lexicographically first role tuple in that order. Across the 24,000 placements counting both edits and arms this applies 36 times for the best permutation and 12 times for the repeated reading. Individual hypothesis accuracy is 60.1\%.

\begin{table}[t]
\centering\small\setlength{\tabcolsep}{3.9pt}
\begin{tabular}{@{}lrrrr@{}}
\toprule
Policy & B & C & Circa & SNLI\\
\midrule
Fixed, first &67.5&63.3&56.6&59.1\\
Fixed, second &66.4&57.5&63.6&58.3\\
Fixed, third &67.2&62.5&60.5&59.4\\
Estimated role &95.8&76.7&65.8&63.6\\
Adaptive &96.1&78.3&68.8&65.8\\
Marginal &--&--&68.3&66.5\\
\bottomrule
\end{tabular}
\caption{Accuracy on the singleton (\%) for the same changed triples. The fixed roles in order are firm, open, declined for bookings, affirmative, conditional, negative for Circa, and entailment, neutral, contradiction for SNLI. Marginal uses probabilities available on the two human-written datasets.}
\label{tab:priority}
\end{table}

\paragraph{Additional comparisons.}
On an odd assignment with a warning, score each rotation by summing the products in Equation~\ref{eq:soft} over the readings in $H_1$ whose singleton it preserves. Choosing the highest sum maximizes expected singleton accuracy within this model. Table~\ref{tab:priority} compares this marginal rule with Adaptive, which takes the single best reading. The difference is $+0.68$ points [0.03, 1.33] for SNLI and $-0.57$ [$-1.75$, 0.61] for Circa. Both comparisons are exploratory.

\paragraph{What the mixture measures.}
On each changed placement the old assignment is odd. The three possible rotations preserve three different answers. We record the role for which Adaptive's choice agrees with the old assignment. Its frequency vector $w$ is computed over repeated inputs conditional on a change, using the same weighting of groups as in the main evaluation. For each role $j$, let $S_j$ be the overall Single accuracy of always protecting $j$. The control in Table~\ref{tab:matched} is $\sum_j w_j S_j$. All policies agree off the changed set. Both the weights and accuracies are recalculated for each bootstrap sample. This is an evaluation control using the observed distribution of protected roles.

\section{Data, prompts and training details}
\label{app:setup}
\paragraph{Source material.}
A writing prompt requests an English message body that could belong to any supplier. It prohibits service names, signatures, dates and other identifiers. We sample a common event setting, tone, topic and requested length for each set. We vary the intended role. A firm supplier has no conditions left to meet. An open supplier depends on a specific unresolved condition. A supplier who declines has no possibility of fulfilling the request. The indirect prompt asks for practical next steps, avoiding explicit yes or no and a list of status words. We retain all replies. One message in A names lighting. No event keys, intention flags or placement indices enter the endpoint features. All 2,040 source replies covering the two logs and panels A and B have distinct lowercased word sequences. For each test reply we measure its maximum Jaccard similarity to the 960 training replies using sets of lowercased word trigrams. Medians are .135 in A, .138 in B and .048 in C. One of 360 replies in A, two of 720 in B and none of 240 in C reach .5. Reuse of shorter phrases remains possible.

For example, the first writer event contains the reply \emph{We'd love to take this on, though there's one thing we still need to sort out with our subcontractor before we can commit.} The reply appears in the lighting thread in one placement. The matching Chinese handover includes
\begin{CJK*}{UTF8}{gbsn}灯光供应商有意承接，但还需与其分包商敲定，尚未承诺\end{CJK*} (\emph{D\={e}nggu\={a}ng g\={o}ngy\`{\i}ngsh\={a}ng y\v{o}uy\`{\i} ch\'{e}ngji\={e}, d\`{a}n h\'{a}i x\={u} y\v{u} q\'{\i} f\={e}nb\={a}osh\={a}ng qi\={a}od\`{\i}ng, sh\`{a}ngw\`{e}i ch\'{e}ngnu\`{o}}), meaning ``The lighting supplier is interested but still needs to settle matters with its subcontractor and has yet to commit.'' The writer learns from the handover, without a label for openness.

\paragraph{Reader questions.}
The teacher sees the handover and one of the following instructions. The service options follow it.
\begin{enumerate}
\item You manage backup bookings for sound, lighting, and catering. Based solely on the handover brief, which backup can you safely cancel before the next deposit is due?
\item You have time for one call before the planning meeting. Using only the handover brief, which supplier should you phone to clarify a condition that could still affect their availability?
\item You can issue one work order to a replacement contractor today. From the handover brief alone, which service should you reassign because the original supplier has turned down the job?
\end{enumerate}

\paragraph{Teacher records.}
We use \texttt{deepseek-flash} with thinking disabled, temperature and top-$p$ both 1, and limits of 280 tokens for text and one for choices. We average first-token probabilities across all six mappings of the services to answer letters. All three probabilities were present in every scored three-way call. We normalize over letters and undo the mapping before averaging. The sampled token fell outside the choices five times in the initial data, with complete probabilities retained. There were 8,640 reader-training, 12,960 A and 12,960 B choice calls. An individual answer mapping agrees with the averaged teacher winner 92.8\% of the time in A. The model receives no test handover. The supplier call logs for A and B date to 21 December 2026 UTC. The two failure logs are empty. We have the service alias but no immutable model snapshot or generation seed. We likewise have no precise version for the two GPT-based batches in C.

\paragraph{Disagreement by style.}
Of 360 regular placements in A, the teacher selects the firm supplier for cancellation in 242 and the declining one in 118. On the 360 indirect placements those counts are 114 and 245, with one open supplier selected. Under either reply style, the teacher can select the same supplier for two questions. The three answers come from separate calls. No rule requires them to form a permutation.

\paragraph{Generator and format change.}
Two isolated sessions of the same GPT-based assistant each wrote 30 sets in a batch. We requested professional emails of 15--45 words with a common event and tone per set. Each set contained firm, open and declining replies and one extra reply. We cycled through the six ordered target--duplicate pairs five times per session. Joint recovery was 29/30 in each session. Repeated-target recovery was 25/30 and 27/30.

\paragraph{Fit and implementation.}
We lowercase and concatenate word unigrams and bigrams (up to 2,048 features) and character 3--5-grams (up to 4,096). We require document frequency of two, fit on the 720 distinct writer replies, use sublinear term frequency and scale each normalized block by $1/\sqrt{2}$. Handovers are requested as a single paragraph of about 90 Chinese characters or 55 English words. A clause without a new service inherits the most recent service set. Clauses with ambiguous assignment are skipped. We embed a placeholder when no clause can be found, in 57/4,320 Chinese writer slots, 82/4,320 English writer slots and 29/1,440 English reader slots. The normalized clause embeddings have dimension 1,024.

We use randomized singular value decomposition with eight iterations and seed 11833, ridge penalty 1, and $k$-means with 20 initializations and seed 27318. The reader inputs are centered on the reader log and divided by the root mean squared centered norm. Each output has a free intercept. We split credit uniformly for ties. Repeating the Chinese codebook fit for seeds 0--29 gives identical designated intention scores on B.

\paragraph{Comparisons.}
The whole-report model subtracts the mean embedding over each writer event's six placements, projects onto eight axes and fits one linear map on concatenated service features. Reader reports are centered over the reader log. Shuffles permute writer-report targets independently within each event. The sign control thresholds coordinates at zero at both endpoints and refits the reader. The English lexical control replaces clause embeddings with character TF--IDF (2--4-grams, up to 4,096 features). English and Chinese writer reports are generated separately for the same source events.

The paired regression in Table~\ref{tab:bind} uses the original reader replies with service-specific features and direct choice supervision. The paired assignment in Table~\ref{tab:main} shares its predictor across services. For each of 240 reader replies it averages the teacher's probability of selecting its service over the six placements for each purpose. A centered ridge map predicts these three scores from reply features. The assignment maximizing summed scores supplies the symbol. Both paired comparisons see extra information unavailable to the proposed fits.

The supplier reader-only model fits its vocabulary and shared ridge map on the 1,440 English clauses in the reader log. Targets are the probabilities of choosing that service for each purpose, centered by $1/3$. We apply the same predictor to the original replies at test time, then select the maximum-sum assignment. This control has no writer log and uses the same word and character feature settings as the supplier writer.

\paragraph{Analysis timing and intervals.}
Local hashes record the fits and predictions. We fitted the initial models in Table~\ref{tab:bind} before collecting teacher choices on A. B added the codebook and continuous English lexical model. Joint recovery in B, code switches, the word check, extra controls in Table~\ref{tab:main}, capacity and prototypes were analyzed retrospectively. For C we fixed the three-bit writer, the raw dot product extension and targets before scoring. Other comparisons on C are exploratory. Bootstrap strata are style for A, ordered pair by style for B, and ordered pair by writing context for C. Paired differences use common draws. Local records document the fitting sequence and do not constitute preregistration.

\section{Alphabet size and detection bounds}
\label{app:proof}
\begin{table}[t]
\centering\small
\begin{tabular}{@{}lrr@{}}
\toprule
What a reader may request & Symbols & Bits\\
\midrule
Choice if guaranteed unique & 6 & 3\\
Unique choice or abstention & 16 & 4\\
Every service's status & 27 & 5\\
\bottomrule
\end{tabular}
\caption{Minimum number of symbols and fixed bits for exact answers over three services with three possible statuses. The writer sees the statuses, the question arrives later, and no side information about the event is available. These are counting bounds.}
\label{tab:cost}
\end{table}

Table~\ref{tab:cost} summarizes the three contracts. Fix the three texts. A symbol decodes to a triple of service choices, one per purpose. It can match at most one of the six intended triples exactly. For $K$ symbols joint recovery is therefore at most $\min(1,K/6)$.

For mean individual accuracy, count the hits for one decoded triple against all six permutations. If its entries are all distinct, the sorted counts are $(3,1,1,1,0,0)$. With two equal they are $(2,2,1,1,0,0)$. With all equal each count is one. Relative to a budget of one hit per permutation a symbol can add at most two. Across the six assignments there are 18 questions, so for $2\le K\le6$ the mean is bounded by $(6+2K)/18$. To attain it, include $012$ and $021$ as decoded triples and choose any other $K-2$ permutations. Each omitted permutation agrees in one place with at least one of the first two. Assign it accordingly. For $K=1$ the mean is $1/3$. Randomized schemes mix deterministic ones and cannot improve the bounds. If the symbol names the correct service for one fixed purpose, the remaining two services can exchange roles. This yields joint accuracy $1/2$ and mean $2/3$ at best. The analysis code additionally enumerates all 203 partitions of the six assignments.

\paragraph{Beyond three services.}
For $n\ge 2$ services and $n$ statuses, the minimum alphabet sizes for the same three requirements are
\begin{equation}
 n!,\qquad n!+\sum_{k=0}^{n-2}\binom{n}{k}^{\!2} k!,\qquad n^n .
\end{equation}
For the first requirement, extend any partial assignment of unique statuses to a permutation. All $n!$ permutations are necessary because each pair differs on some valid query. For the middle requirement, choose the $k$ singleton statuses, the $k$ services they occupy, and a bijection between them. For $k\le n-2$, assigning all remaining services one unused status realizes that answer pattern. Exactly $n-1$ singletons are impossible, and $n$ gives the full permutations. For the last requirement every status vector needs its own symbol. Taking ceilings of base-two logarithms gives the fixed widths. With five services these are 7, 10 and 12 bits. The gap reflects which distinctions readers may need, even with a perfect writer.

\paragraph{Detecting one pair for general $n$.}
Fix a duplicated status $d$ and a missing status $l$. Any placement with $d$ twice has $n-2$ singleton statuses. Their positions determine the assignment because $d$ must fill both remaining slots. Thus the $N/2$ repeated assignments are distinguishable by valid queries. Equivalently, replacing $l$ by $d$ maps the $N$ permutations onto these assignments two to one, with one completion of each parity. Under uniform placement each assignment has probability $2/N$.

This proves the repeated-side count used in Equation~\ref{eq:optimal}. It holds separately for every $(d,l)$, so the same bound holds for any mixture of pairs under uniform placement within each pair. The same argument holds conditional on a fixed valid query if placements remain uniform within each condition and pair. When averaging over queries, we give each query the same weight in both conditions. No query need be known to the writer. The construction selects the even completion for every pair. Perfect detection needs disjoint alphabets for the $N$ balanced and at least $N/2$ repeated assignments, hence $3N/2$ symbols. With three roles this is nine. We checked every assignment with one pair for $n=3,4,5,6$ (18, 144, 1,200 and 10,800 patterns).

\paragraph{If false alarms are forbidden.}
Write $t=K-N$, where $0\le t\le N/2$. All $N$ balanced assignments must now receive unmarked symbols. At most $t$ marked symbols remain, giving sensitivity at most $2t/N$ if every valid answer is correct. Copy any $t$ even permutations. On a repeated input use the copy when its even completion has one, otherwise use the unmarked original. This attains the bound. With three roles and eight symbols the limit is two thirds. A text classifier can still falsely predict a pair on a balanced input.

\paragraph{What an optimal detector can learn from a noisy trigger.}
For the parity code with copies, assume a permutation-invariant trigger and equivariant role predictions, with unique maxima. Conditional on a trigger, each of the $N/2$ marked symbols occurs equally often. Indeed each predicted assignment with a pair yields every even completion twice across the $N$ placements. Without a trigger the $N$ original symbols are uniform. Both conditional distributions are independent of the true composition after fixing whether the trigger fired.

With $t$ aliases let $a=1/2-t/N$. The mass of marked symbols given true condition $r$ is $a+(1-a)u_r$. For $u_1>u_0$ every marked symbol is more likely under repetition and every unmarked symbol less likely. Consequently the detector in Section~\ref{sec:warning} maximizes balanced accuracy among all detectors observing this code alone. If $u_1<u_0$, reverse its decisions. In either case the optimum for this fixed code is
\[
 \tfrac12+\tfrac12(1-a)|u_1-u_0|.
\]
Selecting the sign in hindsight requires outcome information. Our experimental tables keep the same direction throughout.

For Adaptive, an odd assignment changes on a warning and an even assignment retains its rotation. For any fixed triple of texts with a warning, cycling its three slots preserves the parity of the old assignment. The predicted singleton moves with its text. For either parity, the output therefore cycles through the three marked symbols once, giving the same conditional law as the direct rule. Without a warning, both rules send the same original symbol. This proves that with three roles there is no further repetition signal in the particular marked symbol used by Adaptive.

\section{Changing the encoding to flag repetition}
\label{app:extension}

\paragraph{Six symbols with new answers.}
For the direct cyclic rule in Section~\ref{sec:matched}, number prototypes in the order of center zero. The rotations of $(0,1,2)$ correspond to booking symbols \texttt{000}, \texttt{010} and \texttt{101}. If independent predictions contain one pair and a singleton at position $i$ with prototype $j$, take the rotation offset $(j-i)\bmod 3$. If the three indices are all equal or all distinct, retain the original code. Readers answer the original questions using the unchanged lookup table. A separate detector treats any rotation as evidence of repetition. Even without recoding, a rotation occurs in half of the six placements of every triple. If the independent predictions trigger recoding on a fraction $u$ of triples, the warning rate is therefore $(1+u)/2$.

The direct rule follows the estimated singleton for every predicted pair, including cases where the original assignment was already even. The detector has sensitivity and false-positive rate of 97.8\% and 55.6\% in B, 93.3\% and 70.0\% in C, and 85.4\% and 78.5\% on the 362 Circa questions. These high false-positive rates explain why even a sensitive detector can be a poor guide. For each Circa question we use a single balanced triple and all six ordered choices of target and duplicated stance. We resample whole questions. The drop in repeated-target accuracy is 1.9 points [0.0, 4.2] in B, 10.8 [6.7, 15.8] in C and 2.7 [1.3, 4.2] on Circa. This analysis uses two-sided 95\% paired percentile intervals with 8,000 draws, seed 73181 for suppliers and 256104 for Circa. It was designed after the original results were known.

\paragraph{Two spare symbols.}
Use \texttt{110} and \texttt{111} for the first two even permutations in cyclic order. These copy \texttt{000} and \texttt{010} for bookings and \texttt{000} and \texttt{011} for Circa. For the cyclic code with copies the detector marks these copies and the third rotation. For copies alone the detector marks only the copies. If the desired rotation is unavailable as a copy, this second rule sends the original model assignment. For the rule keeping all choices, copy only a triggered original assignment when possible. All three use the same prediction of exactly one pair. We verify packing and reading each message, including all repeated placements. The cyclic codes with six and eight symbols agree on every role choice and differ only in their signals. Their paired gain in B is 14.1 points [13.1, 15.0].

\paragraph{How common is repetition?}
Given prevalence $p$, sensitivity $s$ and false positive rate $f$, the fraction of positive signals that are correct is $ps/(ps+(1-p)f)$. Table~\ref{tab:prior} changes only the prior. With equal costs for the two detection errors, the reduction in error relative to never signaling is $ps-(1-p)f$. At $p=.20$ the copies-alone rule in B reduces error by 6.8 points and the cyclic rule with copies increases it by 1.5 points. Neither beats silence at 5\%. These calculations exclude the cost of wrong role answers.

\begin{table}[t]
\centering\small
\setlength{\tabcolsep}{4pt}
\begin{tabular}{@{}lrrrr@{}}
\toprule
Rule & 1\% & 5\% & 20\% & 50\%\\
\midrule
Cyclic & 1.7 & 8.5 & 30.6 & 63.8\\
Cyclic with copies & 3.6 & 16.4 & 48.1 & 78.8\\
Copies alone & 8.0 & 31.2 & 68.3 & 89.6\\
Keep every choice & 8.0 & 31.2 & 68.3 & 89.6\\
\bottomrule
\end{tabular}
\caption{Precision (\%) for booking panel B at four hypothetical repetition rates. The final two rules have identical precision because both sensitivity and false positive rate halve when keeping every choice.}
\label{tab:prior}
\end{table}

\paragraph{Relaxing the alphabet to five bits.}
Can the same weights supply a fuller record? We remove the one-of-each constraint in Equation~\ref{eq:assign} and choose $\arg\max_j z_i^\top c_j$ for each thread separately, before centering. Three ternary symbols pack into five bits. This is a new encoding of the replies. A receiver cannot recover the deleted information by expanding a previously transmitted three-bit index.

This extension is exploratory. Any additive bias per prototype cancels under a permutation and can matter when a prototype repeats. We use zero bias, inspect alternatives on B and fix the rule for C (Table~\ref{tab:extend}). On B it recovers the entire repeated assignment in 162 of 180 events (90.0\% [86.1, 93.9]) and detects repetition with 92.8\% accuracy across both conditions. The training logs contain no repeated assignments. On C the corresponding figures are 33 of 60 (55.0\%) and 75.8\%. The five-bit detector flags any duplicate. Three identical predictions count here but cannot supply the singleton needed by the writer in Table~\ref{tab:recode}. This accounts for two repeated inputs in B and three in C, with no change on balanced inputs.

The three vectors in Figure~\ref{fig:code} are approximately $(-.1115,-.1345)$, $(-.1013,.1380)$ and $(.2128,-.0035)$ for firm, open and declined. We verify the block labels and Equation~\ref{eq:assign} across all B and C placements.

\begin{table}[t]
\centering\small
\setlength{\tabcolsep}{4pt}
\begin{tabular}{@{}lrrrr@{}}
\toprule
 &\multicolumn{2}{c}{B}&\multicolumn{2}{c}{C}\\
\cmidrule(lr){2-3}\cmidrule(l){4-5}
Five-bit rule & Bal. & Rep. & Bal. & Rep.\\
\midrule
Raw dot product & 88.9 & 90.0 & 60.0 & 55.0\\
Raw cosine & 88.3 & 90.0 & 61.7 & 55.0\\
Raw Euclidean & 86.7 & 88.3 & 55.0 & 45.0\\
Centered dot product & 98.9 & 75.6 & 86.7 & 40.0\\
Centered cosine & 98.9 & 75.6 & 86.7 & 38.3\\
Centered Euclidean & 96.1 & 72.8 & 86.7 & 35.0\\
\bottomrule
\end{tabular}
\caption{Exact recovery of all three status labels (\%). Centering uses the other replies as a reference. It helps when each status occurs once. A repeated status changes the reference itself.}
\label{tab:extend}
\end{table}

Table~\ref{tab:extend} compares variants inspected on B. Raw refers to coordinates before centering. On repeated inputs the raw dot product gets 96.3\% of individual labels right in B and 81.1\% in C. Complete recovery requires all three labels. The four-bit minimum is a counting bound. Appendix~\ref{app:human} also evaluates one four-bit decision rule on Circa.

\section{Additional binding controls}
\label{app:controls}
\subsection{Teacher agreement on bookings}
We fit a continuous writer on whole-report embeddings and a service-specific alternative. The reader fits a separate decision function for each question. In A we use both intended choices from the scenario design and teacher agreement for all three questions. In B the teacher is asked only the question for the role that remains unique in both conditions. We evaluate the learned readers on all three design questions on the balanced side. C uses the design alone. All three panels use every placement.

\begin{table}[t]
\centering\small
\setlength{\tabcolsep}{3.4pt}
\begin{tabular}{@{}lrrrr@{}}
\toprule
Supervision & Teacher & Design & Joint & All 6\\
\midrule
Whole, 8 real & 57.0 & 55.6 & 10.3 & 0\\
\quad Shuffled & 32.4 & 32.2 & 5.4 & 0\\
Service, 6 real & 82.5 & 99.6 & 98.8 & 117\\
\quad Shuffled & 31.4 & 29.0 & 6.3 & 2\\
\quad Six sign bits & 83.2 & 84.1 & 52.9 & 37\\
\midrule
Service, English & 83.0 & 99.2 & 98.1 & 113\\
Paired regression & 86.0 & 92.0 & 76.4 & 55\\
\bottomrule
\end{tabular}
\caption{Panel A. Teacher and Design score 2,160 choices (\%). Joint scores 720 balanced placements (\%). All 6 counts events correct in every placement out of 120. Shuffles break the link between inboxes and reports. Paired regression uses raw replies and choices together.}
\label{tab:bind}
\end{table}

\paragraph{Ignoring the service slots.}
Even if a reader could inspect all teacher answers in hindsight and select the best fixed service per event and purpose, it would agree with the teacher on only 38.5\% of A. This bound applies to systems that ignore which slot contains which text. The whole-report writer reaches 57.0\% [54.7, 59.2]. Keeping the service clauses separate brings agreement to 82.5\% [80.8, 84.2], a paired gain of 25.5 points [22.6, 28.3]. This comparison changes the sharing of the predictor and the centering operation together with the split into clauses.

\paragraph{What would teacher agreement select?}
Thresholding the six coordinates at zero and refitting the readers moves teacher agreement from 82.5\% to 83.2\%, while joint recovery falls from 98.8\% to 52.9\%. The teacher picks the intended supplier 99.0\% of the time for clarification and replacement but only 49.4\% for cancellation.

The disagreement is highly specific. Of 720 placements, the teacher cancels the backup associated with the firm supplier in 356 and with the declining supplier in 363. Even when both other decisions match the design, the split is 347 versus 358. The prompt may invite different readings of which booking is being cancelled. Without independent adjudication, we cannot attribute the disagreement to a teacher error.

\begin{table*}[t]
\centering\small
\setlength{\tabcolsep}{3.95pt}
\begin{tabular}{@{}lcrrrrrrrrrr@{}}
\toprule
 & & \multicolumn{2}{c}{B, teacher} & \multicolumn{4}{c}{B, design} & \multicolumn{4}{c}{C, design}\\
\cmidrule(lr){3-4}\cmidrule(lr){5-8}\cmidrule(l){9-12}
Writer supervision & Message & Bal. & Rep. & Bal. & Rep. & Joint & All 6 & Bal. & Rep. & Joint & All 6\\
\midrule
Whole report, \ZH & 8 real & 55.0 & 57.3 & 55.6 & 57.8 & 9.9 & 0 & 49.4 & 49.7 & 9.7 & 0\\
Service clauses, \ZH & 6 real & 82.1 & 95.4 & 99.7 & 99.5 & 96.0 & 169 & 92.8 & 89.4 & 81.9 & 40\\
\quad Sign quantization & 6 bits & 83.8 & 92.8 & 84.4 & 96.6 & 50.5 & 49 & 84.7 & 81.9 & 59.7 & 26\\
\textbf{Service clauses, \ZH} & \textbf{3 bits} & 81.9 & 93.6 & 99.4 & 97.8 & \mainval{99.4} & 179 & 96.7 & 86.7 & \mainval{96.7} & 58\\
Service clauses, \EN & 3 bits & 81.9 & 93.1 & 99.4 & 97.2 & 99.4 & 179 & 96.7 & 86.7 & 95.0 & 57\\
\midrule
Whole report, \ZH$^\dagger$ & 3 bits & 43.4 & 40.8 & 42.3 & 41.0 & 8.1 & 0 & 37.2 & 38.1 & 5.3 & 0\\
Shuffled clauses, \ZH$^\dagger$ & 3 bits & 34.2 & 36.8 & 32.1 & 35.7 & 12.3 & 17 & 18.3 & 19.2 & 8.3 & 5\\
Character clauses, \EN$^\dagger$ & 3 bits & 82.4 & 93.1 & 100.0 & 97.2 & 100.0 & 180 & 93.3 & 83.3 & 93.3 & 56\\
Reader log only$^\dagger$ & 3 bits & 81.7 & 89.5 & 98.3 & 91.1 & 97.2 & 175 & 86.7 & 73.3 & 83.3 & 50\\
Paired assignment$^\dagger$ & 3 bits & 81.9 & 90.2 & 99.4 & 92.8 & 99.4 & 179 & 93.3 & 76.7 & 93.3 & 56\\
\bottomrule
\end{tabular}
\caption{Panels B and C. Bal.\ and Rep.\ score the designated question (\%). Joint is the percentage of balanced placements with all three design answers correct, out of 1,080 in B and 360 in C. All 6 counts complete events out of 180 and 60. B's joint test, rows marked $^\dagger$ and secondary C comparisons are retrospective. \ZH\ and \EN\ indicate the language of writer reports. Readers use English.}
\label{tab:main}
\end{table*}

\paragraph{Why the reference matters.}
On B, teacher agreement moves from 81.9\% to 93.6\% after replacement, a gain of 11.8 points [8.5, 14.7]. Agreement with the designated intention moves from 99.4\% to 97.8\%, a change of $-1.7$ points [$-3.3$, 0.0]. The cancellation subset isolates the difference. The model picks the firm service throughout, while the teacher's agreement with that reference changes from 51.7\% to 91.1\%. The teacher reads a newly generated handover after the edit. The change therefore includes both rewriting and decision making. Judging the model against the teacher alone would give the impression that it had become better at locating a commitment it already tracked.

\subsection{Report centers on Circa}
We fit three prototypes $c_j$ directly to centered teacher vectors $v_{gi}$ for reply $i$ in writer group $g$. We alternate assignments and averages to minimize
\begin{equation}
 \sum_g\min_{\pi\in S_3}\sum_i\|v_{gi}-c_{\pi(i)}\|^2 .
 \label{eq:constrained}
\end{equation}
The prototypes sum to zero. We train the sparse writer in their two-dimensional span and use the six permutations of these same report prototypes as centers. We select one global mapping to stances by agreement on reader reports.
\begin{table}[t]
\centering\small
\setlength{\tabcolsep}{3.4pt}
\begin{tabular}{@{}lrrrr@{}}
\toprule
&\multicolumn{2}{c}{362 dev.}&\multicolumn{2}{c}{102 extra}\\
\cmidrule(lr){2-3}\cmidrule(l){4-5}
Three-bit model & Joint & All 6 & Joint & All 6\\
\midrule
SVD + $k$-means & 27.1 & 0 & 21.6 & 0\\
Shuffled reports & 19.9 & 72 & 21.6 & 22\\
Reader log only & 61.3 & 222 & 66.7 & 68\\
Report centers & 75.1 & 272 & 68.6 & 70\\
\midrule
Paired, reader data & 81.5 & 295 & 79.4 & 81\\
Paired, writer data & 85.6 & 310 & 81.4 & 83\\
\bottomrule
\end{tabular}
\caption{Circa majority labels. Joint scores 2,172 and 612 balanced placements (\%). All 6 counts questions with all placements correct. Paired controls see replies and labels together. The extra panel uses a broader vote pooling rule.}
\label{tab:human}
\end{table}

\paragraph{A comparison on unused questions.}
On the 362 development questions, report centers outperform a character model trained only on reader paraphrases by 13.8 joint points [7.5, 19.9]. We then fixed the model and scored 102 unused questions with a broader voting rule (Table~\ref{tab:human}). The difference shrinks to two questions, 70 versus 68, or 2.0 points [$-10.8$, 14.7]. An advantage over this control remains uncertain.

\paragraph{What the grouping buys.}
On the extra panel, changing only the SVD projection to the prototype span raises joint recovery with $k$-means from 21.6\% to 71.2\%. Several later controls exceed the report centers, including one that embeds questions and replies directly (77.5\%, Appendix~\ref{app:human}).

\paragraph{An example of a soft warning.}
Consider a question about salads. The replies are \emph{More or less}, \emph{If I can make my own dressing} and \emph{I prefer soups}. Replace the first with \emph{Only when they have chicken}. The hard rule predicts repetition twice, first two negatives, then two conditional replies. The soft rule flags only the second triple in this order, matching the pooled votes. The first reply has no majority under strict voting.

\section{Circa protocol and sensitivity}
\label{app:human}
\paragraph{Constructing the data.}
We use the public Circa corpus of 34,268 replies in ten social situations \citep{circa}. Under the original majority rule (\texttt{goldstandard1}), 1,147 context--question pairs have at least one affirmative, conditional affirmative and negative reply. Of these, 373 have at least two replies per category. For the replacement test we sample two per category, retain six distinct answers and keep one group per normalized question. This gives 362 development groups. We remove their normalized question and answer strings from the training candidates, keep complete groups with distinct answers and one group per normalized question, and randomly split the resulting 686 groups. Normalization lowercases and extracts word sequences. Both training sets share the ten situations. Twelve normalized reply strings occur in both training logs. Development questions and answers are disjoint from both logs under this normalization.

The extra panel uses \texttt{goldstandard2}, which pools probable yes and no with their respective categories before majority voting. We exclude all normalized questions and replies already used. We sample a distinct answer from each category where possible, giving 102 additional triples. The balanced assignment model was fixed before scoring that sample. This grouping changes the original single-answer task.

\paragraph{Vote uncertainty.}
Of the 1,086 replies used in the balanced development triples, 561 receive unanimous raw votes and 129 have a one-vote gap between the two most common answers. The strict and pooled labels agree on all 1,086. Among 306 extra-panel replies, 101 are unanimous, 67 have a one-vote gap and 33 have a tie for first before pooling. The two released label fields differ on 119 replies. Both question selection and the voting rule therefore affect comparisons across panels.

\paragraph{From paraphrases to decisions.}
For each of the 2,058 training replies we submit only the public fictional context, question and reply. The teacher is asked to report the implied stance in one short sentence, making conditions explicit. Each output corresponds to a single respondent, so the service glossary is unnecessary. No test reply goes to the teacher. For the writer we concatenate the English question and reply with fixed field names. For each balanced triple the reader target specifies the position of each human-labeled stance. We evaluate all placements, counting questions as the bootstrap units. In the 362-question panel we also replace one distractor for each ordered choice of target and repeated stance. The report-center reader locates the target in 72.9\% [70.9, 74.8] after replacement and is correct on both sides in 67.4\% [64.7, 70.0].

\paragraph{Fitting.}
We initialize the three vectors in Equation~\ref{eq:constrained} with a single training group and try 20 such starts, keeping the best training objective. We alternate up to 80 times or until every coordinate changes by less than $10^{-10}$. At test time a symbol represents an assignment to these unnamed vectors. The reader chooses from six global mappings using only the reader log. A reader-only control fits a shared character TF--IDF ridge classifier on English paraphrases, applies it directly to the test replies with questions and maximizes the summed scores over permutations. Paired controls use word and character features of original text with human labels on the indicated split. A shuffled control reassigns reports within each writer group before fitting. None of these models accesses test annotations at inference.

\paragraph{A fixed answer across different replies.}
Keep the negative reply in Section~\ref{sec:human}. Replace the others by \emph{Spicy is my favourite} and \emph{As long as it doesn't burn my tongue}. The code stays \texttt{000}. Swap the replacements and it becomes \texttt{010}. The reader now follows the condition to the first respondent.

We average over three fixed stances, eight initial triples (two replies per stance) and six placements per question. Each replacement uses the unused reply with the same majority label. Other details can differ. We require all choices to be correct on the original, replacement and exchanged inputs. For the permutation code the last two succeed together. The test adds consistency across distinct replies. We resample the 362 questions in 8,000 paired draws. Report centers score 62.7\% [58.7, 66.6], the reader-only model 47.7\% [43.6, 51.7] and SVD with $k$-means 7.0\% [6.1, 7.9]. The paired gain over the reader-only model is 15.0 points [10.2, 19.8]. The original 102 extra triples contain one reply per stance. The separate repetition experiment below adds replies to these same questions.

\paragraph{Additional answers for the 102 questions.}
We return to the public TSV and retain every row from the same context and exact question with an eligible pooled label and a normalized answer string absent from both training logs, the development sample and all 306 original extra-panel answers. All 102 questions have at least one alternative. The 552 new rows have 550 distinct normalized answer strings across questions. They include 288 affirmative, 117 conditional and 147 negative answers. For 439, strict and pooled labels agree.

Each new row replaces either of the two original answers whose labels differ from its own. Three different strings occur in every triple. This gives 1,104 matched edits and 6,624 repeated placements. We average replacements within question, then average the 102 questions. We check all 612 balanced predictions against the saved reader outputs. Both arms use the same pooling rule. This tests new replies to known questions. We inspected the available labels and counts before scoring. No rephrasing or new teacher call enters this test.

On the 362 development questions, hard decisions trigger on 70.9\% of repeated and 56.9\% of balanced triples. The six-symbol cyclic rule gains 3.5 detection points [2.0, 5.0] and costs 14.5 joint points [10.9, 18.1]. With eight symbols the role predictions stay identical, and balanced detection accuracy reaches 55.8\% [53.4, 58.3].

\paragraph{Averaging over readings.}
The extra scoring rule was designed after viewing the hard predictions. It uses the two replies per stance in each of the 362 development questions, giving 2,172 labeled examples for calibration. The prototype scores are fixed. For stance $j$ we set
\[
 p_{ij}=\operatorname{softmax}_j(\alpha z_i^\top c_j+\beta_j).
\]
Fixing the last offset at zero, we maximize conditional log likelihood by Newton steps and obtain $\alpha=197.26$ and offsets $(.0555,.1146,0)$. On a permutation, all offsets occur once. Since $\alpha>0$, the original assignment is unchanged. We check this for every placement.

For a set of possible assignments $H$, our score is
\[
 L(H)=|H|^{-1}\sum_{s\in H}\prod_i p_{i,s_i}.
\]
Take $H_0$ to contain all permutations and $H_1$ all assignments with one pair. The averages give equal weight to configurations within each hypothesis. This is a modeling choice, since the distribution of replacements depends on which answers are available. Trigger if $L(H_1)>L(H_0)$ and preserve the singleton roles of the largest product in $H_1$. Otherwise keep the original answer. The product ignores correlations induced by shared wording.

On the 102 questions, soft trigger rates are 67.5\% on repeated and 46.1\% on balanced inputs. Relative to the hard rule with the same calibration, the gain in balanced detection accuracy is 6.4 points [2.0, 11.1]. Relative to the original permutation code the direct rotation rule with a soft warning loses 8.3 joint points [2.0, 14.7]. The version preserving every original choice gets 53.6\% [52.0, 55.1] balanced detection accuracy. We use the same 8,000 paired question draws for all comparisons. The intervals condition on the calibration fit.

\paragraph{Refitting on suppliers.}
We also fit the constrained variant on the original supplier logs with the reader mapping chosen by mean teacher probability. Joint recovery remains 99.4\% on B and 96.7\% on C, with repeated-target scores of 97.8\% and 86.7\%. The main supplier comparisons retain the original fitted endpoints. The constrained and unconstrained variants agree on the full output tuple in 2,874 of 2,880 A and B assignments.

\begin{table}[t]
\centering\small
\setlength{\tabcolsep}{3.1pt}
\begin{tabular}{@{}llrr@{}}
\toprule
Axes & Centers & 362 & 102\\
\midrule
SVD & $k$-means & 27.1 & 21.6\\
SVD & Permutations & 76.5 & 69.6\\
Prototype & $k$-means & 83.0 & 71.2\\
Prototype & Permutations & 83.7 & 71.6\\
Prototype & Report centers & 75.1 & 68.6\\
\bottomrule
\end{tabular}
\caption{Exploratory joint recovery (\%) with a common ridge readout. The first four rows fit centers to writer predictions. The last reuses the report prototypes.}
\label{tab:abl}
\end{table}

\paragraph{Projection and quantization.}
The SVD and $k$-means model uses only three symbols across six placements on 329 of 362 development questions and 95 of 102 extra questions. With the same clustering and reader, replacing the SVD axes with the prototype span raises joint recovery on the extra panel from 21.6\% to 71.2\%.
Table~\ref{tab:abl} crosses two-dimensional projections with six-symbol quantizers. SVD takes the leading axes of the centered reports. Prototype uses the span of the three vectors from Equation~\ref{eq:constrained}. Permutations fits the same objective again to the writer's outputs in two dimensions. Report centers instead quantize by the original report prototypes projected into their own span. On both sets its ridge table exactly reproduces the frozen global mapping. Constraining only the original reader to maximize summed scores over valid permutations gives 46.5\% and 47.7\%. Across 12 clustering seeds (27318--27329, 20 starts each), ordinary clustering yields 25.6--49.4\% and 21.6--49.8\% with SVD axes, versus 82.9--83.1\% and 70.8--71.4\% with prototype axes. The balanced groups can therefore guide the projection even if the final quantizer is unconstrained.

We checked the compiled writer and reader against the fitted model on 15,816 placements, counting all six target--distractor pairs in the first sample and balanced inputs in both samples.

\paragraph{Direct writer supervision from input embeddings.}
We also replace the Chinese writer paraphrases with embeddings of the English question and reply, optionally including the original social situation. We refit the three prototypes, sparse writer and global mapping for each variant. The reader still trains on the English reports and their labels. No social situation is added to the deployed writer input. The question and reply alone give 295/362 and 79/102 complete questions. Adding the situation offline gives 311/362 and 78/102. Relative to report centers the extra-panel gains are 8.8 points [$-1.0$, 18.6] and 7.8 points [$-2.0$, 17.6]. The exploratory comparison changes input language and format together with paraphrasing. It offers no evidence that writer paraphrases are necessary.

\paragraph{How often is a triple balanced?}
For a descriptive count only, consider every context and question with at least three replies carrying one of the three strict labels. Enumerate unordered triples of distinct rows within each context and question. Pool triples for each normalized question, average within it, then weight questions equally. Among 237,611 triples from 3,250 normalized questions, the question-weighted rate is 7.5\% balanced and 31.6\% all alike. This count includes training rows. It describes combinations of crowd-written alternatives and cannot estimate how often people in conversation agree.

\paragraph{A four-bit abstention test.}
Remove rows whose normalized question or reply appears in the writer, reader, development or extra panel, including the unused alternatives in development triples. Of 21,345 remaining rows, 17,234 have one of the three strict labels, only 225 of them conditional. The same enumeration gives 138,887 triples from 17,211 replies in 2,096 normalized questions. None is balanced. Selecting balanced groups first depleted the remaining sample.

We score each reply with the frozen Circa writer's independent raw dot products. For each of three stance queries return the index of the sole predicted holder, abstaining if the stance is absent or repeated. The resulting answer pattern has one of the 16 values in Table~\ref{tab:cost}. All three answers agree with the majority-derived pattern in 26.0\% of cases, versus 41.1\% for always abstaining. The paired difference is $-15.2$ points [$-16.6$, $-13.8$], using 8,000 bootstrap draws of normalized questions. Per-query accuracy is 63.4\% versus 80.4\%. The writer answers 29.0\% of queries and gets 16.5\% of those answers correct. It recovers 24.4\% of unique targets, which an always-abstaining reader would miss entirely. These are exploratory results on a selected remainder. The six-symbol writer cannot itself abstain. An assignment objective that ranks replies within a group does not calibrate the absolute scores required here.

\paragraph{Abstention on matched inputs.}
For the 102 extra questions we can test the same independent rule on both compositions. It gets the complete answer pattern right on 29.4\% [20.6, 38.2] of balanced and 34.7\% [29.0, 40.5] of repeated inputs. Always abstaining cannot recover either pattern. Per query, independent scoring reaches 46.7\% on balanced and 62.2\% on repeated triples, compared with 0\% and 66.7\% for always abstaining. A correct abstention can dominate this metric when few queries have answers.

\section{Four stances and two singleton answers}
\label{app:four}

With four roles the writer must preserve \emph{two} answers when a pair repeats. A complete permutation code now uses 24 symbols. We test the construction in Section~\ref{sec:sharp} with a different classifier trained on human labels. This separates the coding rule from the handover objective.

\paragraph{Data.}
Start with the Circa rows left after the exclusions for the abstention test, before restricting to three labels. Use the strict affirmative, probable or occasional affirmative, probable negative and negative labels. For each context and question, keep the first row per normalized reply in file order. Hold out groups with all four stances and at least one further distinct reply. For each stance take its first reply as an anchor. Replace each anchor of a different stance by each remaining reply in turn.

This gives 109 questions, 921 test replies, 485 additional replies and 1,455 replacements. We score all 24 placements of each set of four replies, giving 34,920 repeated placements. Each question contributes equally. The questions and replies are disjoint from the three-stance training, development and extra panels under our normalization. Some were included in the earlier residual analysis. This is a separate exploratory task on the same corpus.

\paragraph{Scoring.}
Exclude held-out normalized questions and answer strings from fitting. The remaining 17,162 labeled replies cover 2,004 normalized questions. We concatenate question and reply as before and use the same word and character TF--IDF settings. Fit multinomial logistic regression with inverse-frequency class weights, $C=1$ and an intercept. Each query asks for the position of its stance. We maximize the summed logits over permutations. There are no ties at the maximum.

\begin{table}[t]
\centering\small
\setlength{\tabcolsep}{3.6pt}
\begin{tabular}{@{}lrrrrrr@{}}
\toprule
Code & Joint & Both & Each & TPR & FPR & BA\\
\midrule
Original & 30.3 & 32.6 & 53.3 & 50.0 & 50.0 & 50.0\\
Hard, 24 & 22.9 & 30.0 & 51.6 & 65.8 & 71.6 & 47.1\\
Hard, 32 & 22.9 & 30.0 & 51.6 & 43.0 & 52.6 & 45.2\\
Soft, 32 & 27.5 & 30.4 & 51.2 & 89.5 & 80.1 & 54.7\\
\bottomrule
\end{tabular}
\caption{Four stances on 109 Circa questions (\%). Joint requires all four answers on balanced inputs. Both requires both singleton answers on repeated inputs. Each averages over the two singleton queries \citep[cf.][Sec.~III-B]{zhou2026ibbenchlight}. The other columns follow Table~\ref{tab:recode}.}
\label{tab:four}
\end{table}

\paragraph{Why the direction can reverse.}
The hard rule triggers only when the four independent predictions contain exactly one pair and two singletons. Three or four identical predictions and two pairs fail this test. Predictions with three identical labels and a singleton rise from 21.1\% to 36.1\% after replacement. The trigger fires on 43.1\% of balanced and 31.6\% of repeated inputs. The difference is $-11.5$ points [$-17.7$, $-5.4$]. Adding eight copies amplifies this negative difference, taking BA from 47.1\% to 45.2\% [42.6, 47.8] (Table~\ref{tab:four}).

For the soft rule we use the classifier's own probabilities without further calibration. We average products over 24 balanced and 144 repeated assignments. The soft rule triggers on 76.1\% and 87.3\%, respectively. Its 54.7\% BA [52.1, 57.4] comes with many false alarms. Reversing the hard detector after seeing its sign would give 54.8\%. These numbers illustrate how the sign of the trigger difference changes what extra symbols accomplish.

\section{Reproducibility}
\label{app:replay}
Table~\ref{tab:timing} distinguishes tests of previously fixed models from analyses motivated by their results. In particular the original 102-question comparison precedes the decision to use additional replies to those questions.

\begin{table}[t]
\centering\small
\begin{tabular}{@{}lp{5.30cm}@{}}
\toprule
Stage & Information available when fixed\\
\midrule
A & Models fitted before test choices. The main measure was teacher agreement for whole reports.\\
\addlinespace
B & A results known. Three-bit code fixed before B teacher choices. Joint recovery added later.\\
\addlinespace
C & A and B results known. Original three-bit code and independent five-bit rule fixed before scoring C.\\
\addlinespace
Circa 362 & Used to develop the assignment model and later to calibrate the soft rule.\\
\addlinespace
Circa 102 & Original assignment model fixed before testing balanced triples. Additional replies scored after seeing those results.\\
\addlinespace
Recoding & Exploratory throughout. Soft comparison designed after inspecting the hard decision results.\\
\addlinespace
SNLI & New split and relation model. We tested the alias, direct rotation and fixed entailment rules before designing the matched comparison.\\
\addlinespace
Four roles & Separate classifier and question split. Earlier residual analysis covered some of these rows.\\
\bottomrule
\end{tabular}
\caption{Order of analyses. Local checksums record the versions used for replay. They do not establish prospective registration.}
\label{tab:timing}
\end{table}

The accompanying offline package contains the synthetic replies, handovers, prompts, teacher choice scores, split identifiers, fitted models, predictions and embedding caches. Its Circa files include original row identifiers, votes and the two label fields. The teacher name is the recorded service alias. The package supports replay and refitting from cached observations. Generating the same sample anew would require external model weights and access to the historical services. The replay programs never call the teacher. Running \texttt{python -B run.py} checks the frozen models, enumeration and new analyses. The \texttt{-{}-full} option additionally refits the models from text and cached embeddings, including the controls. The same command checks the code frontier, every matched decision, the SNLI scores and the vote and hypothesis-only controls. The package gives the tested versions, check procedures and data attribution. Performance intervals describe resampling within these particular fitted models and panels.

\paragraph{Checking a paired prediction.}
For the salad example, the initial IDs in the public TSV are 34005, 13024 and 2913. The new first reply has ID 6863. These two inputs occupy entry 194 (counting from zero) of \texttt{Extra\_row\_ids} in \texttt{width.npz}. In the stated order the hard cyclic rule with copies sends \texttt{110} twice. The soft rule sends \texttt{000} and then \texttt{110}. The role reader returns identical answers for the two symbols. Only the detector distinguishes them. The same comparison is available for all six placements in the saved arrays.

\paragraph{Checking the parity result.}
For each repeated assignment, \texttt{diagnosis.py} enumerates both completions for three to six roles. The programs \texttt{width.py} and \texttt{four.py} check the conditional positive rates for every group, the decoding of copies and the identity of all role answers between the two parity codes. The program \texttt{likelihood.py} checks the same properties after changing the trigger and verifies that every best balanced permutation survives calibration.

\paragraph{Checking matched changes.}
The \texttt{extension} directory contains the saved policies, original premises, sensitivity analyses and refitting scripts. The \texttt{frontier.py} check enumerates all encodings in Appendix~\ref{app:frontier}. It tests the equality of the changed sets and the equality of all alarm decisions on every placement, before computing the paired differences. The \texttt{robustness.py} check verifies the restriction to repeated inputs with identical labels under both Circa voting rules and the independent hypothesis-only control. Source text identifiers, license information and the precise correspondence between reported scores and saved arrays appear in the accompanying documentation.

\end{document}